\documentclass[letterpaper]{article} %
\usepackage{aaai2027}  %
\usepackage[hyphens]{url}  %
\usepackage{graphicx} %
\usepackage{natbib}  %
\usepackage{caption} %
\usepackage{algorithm}
\usepackage{algorithmic}

\usepackage{newfloat}
\usepackage{amsmath}
\usepackage{amssymb}
\usepackage{listings}
\DeclareCaptionStyle{ruled}{labelfont=normalfont,labelsep=colon,strut=off} %
\floatstyle{ruled}
\newfloat{listing}{tb}{lst}{}
\floatname{listing}{Listing}

\usepackage{booktabs}

\title{DELVE: Learning Model-Tool Arbitration for Medical Reasoning Localization}
\author{
Xinyi Zeng\textsuperscript{\rm 1,2}\equalcontrib, Cheng Tang\textsuperscript{\rm 1,2}\equalcontrib,
Pinxian Zeng\textsuperscript{\rm 3}, Xuwei Luo\textsuperscript{\rm 1},\\
Jiaqi Cui\textsuperscript{\rm 1}, Junzhi Ning\textsuperscript{\rm 2},
Wei Li\textsuperscript{\rm 2}, Jianghan Shen\textsuperscript{\rm 4},
Jiyao Liu\textsuperscript{\rm 2},\\
Jie Huang\textsuperscript{\rm 5}, Jiashi Lin\textsuperscript{\rm 2},
Ziyan Huang\textsuperscript{\rm 2}, Min Cen\textsuperscript{\rm 2},
Ming Hu\textsuperscript{\rm 2},\\
Junjun He\textsuperscript{\rm 2},
Yirong Chen\textsuperscript{\rm 2}\corresponding,
Yan Wang\textsuperscript{\rm 1}\corresponding
}
\affiliations{
\textsuperscript{\rm 1}Sichuan University\quad
\textsuperscript{\rm 2}Shanghai Artificial Intelligence Laboratory\\
\textsuperscript{\rm 3}University of Macau\quad
\textsuperscript{\rm 4}Nanjing University\quad
\textsuperscript{\rm 5}Nankai University\\
chenyirong@pjlab.org.cn, wangyanscu@hotmail.com
}

\begin{document}

\maketitle

\begin{abstract}
Medical reasoning localization requires inferring the visual evidence requested by an implicit clinical query and localizing its spatial support.
Existing systems typically couple a generalist multimodal reasoner with a specialist vision tool through direct execution or iterative operation, but rarely model how the tool response should influence final evidence selection when the two sources disagree.
We formulate this reliability problem as \emph{model-tool arbitration} and propose \textbf{DELVE}, short for \textbf{D}eliberative \textbf{E}vidence \textbf{L}ocalization, \textbf{V}erification, and \textbf{E}nactment.
DELVE preserves the model-side proposal, summarizes the specialist response using spatial, quality, and consistency signals, and jointly presents them to the reasoner for disagreement-aware arbitration.
The reasoner selects among \textsc{Keep}, \textsc{Refine}, \textsc{Override}, and \textsc{Abstain}: \textsc{Keep} commits the current specialist mask, \textsc{Refine} revises the proposal and re-invokes the specialist, \textsc{Override} falls back to the retained model proposal, and \textsc{Abstain} returns no evidence when localization is insufficiently supported.
We construct \textbf{DELVE-Traj} from a mixture of recorded model-tool interactions and controlled trajectories, using ground truth only offline to derive action-specific arbitration supervision.
Unified Deliberation Distillation initializes proposal generation and arbitration behavior, followed by Arbitration-Aware Reinforcement Learning that optimizes action selection and the quality of the enacted evidence.
We further introduce \textbf{MedArbLoc-Bench} to evaluate model-tool agreement, recoverable disagreement, specialist failure, and evidence absence.
On MedArbLoc-Bench, DELVE improves tight-support-box Localization IoU from 0.430 to 0.572 over the strongest agentic segmentation baseline while achieving an Absence Accuracy of 0.930 on constructed evidence-absent cases with fewer tool calls.
\end{abstract}

\newcommand{\Keep}{\textsc{Keep}}
\newcommand{\Refine}{\textsc{Refine}}
\newcommand{\Override}{\textsc{Override}}
\newcommand{\Abstain}{\textsc{Abstain}}

\section{Introduction}

Medical vision-language models, particularly multimodal large language models (MLLMs), have achieved rapid progress in clinical question answering, report generation, and multimodal reasoning 
\citep{li2023llavamed,moor2023medflamingo,wu2025radfm}.
Yet a clinically plausible response alone provides limited evidence that the model relied on the relevant image content. This motivates linking model conclusions to localized and inspectable visual evidence.

\begin{figure}[t]
\centering
\includegraphics[width=\columnwidth,height=6.8cm]{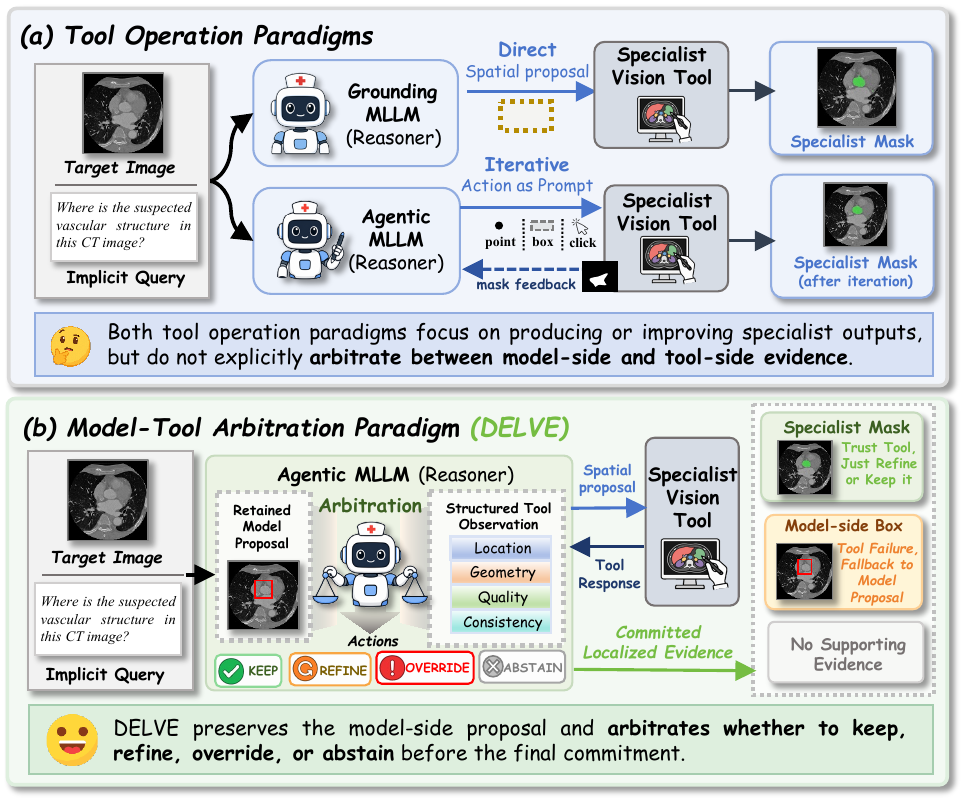}
\caption{
\textbf{From tool operation to model-tool arbitration.}
Direct execution commits the specialist response, iterative operation refines it through tool feedback, and DELVE performs disagreement-aware arbitration before commitment.}
\label{fig:Intro}
\end{figure}

Medical visual grounding typically localizes an explicitly specified category or anatomical structure.
Medical reasoning localization instead starts from an implicit clinical query and requires the model to infer both the requested evidence and its spatial support.
This setting is closely related to reasoning segmentation but differs in the model-tool formulation:  LISA and Seg-Zero directly translate complex or implicit instructions into pixel-level masks, whereas MedReasoner infers the requested clinical evidence and invokes a downstream specialist localization model
\citep{lai2024lisa,liu2025segzero,yan2026medreasoner}.
From a model-tool perspective, the latter follows \emph{direct tool execution}, in which a model-generated proposal is passed to the specialist model to obtain a finer-grained spatial result.

Promptable segmentation models provide a natural specialist component for converting coarse proposals into fine-grained spatial outputs.
SAM produces dense masks from points and boxes, while MedSAM adapts this capability to medical images
\citep{kirillov2023segment,ma2024medsam}.
In \emph{direct tool execution},  the specialist response is typically committed as the final localization without reassessing its reliability relative to the model-generated proposal.
\emph{Iterative tool operation} instead uses tool feedback to generate subsequent spatial actions.
IBISAgent issues clicks from evolving mask feedback, whereas MedSAM-Agent learns box, point, and termination actions for autonomous medical segmentation
\citep{jiang2026ibisagent,liu2026medsamagent}.
These methods demonstrate that feedback-driven interaction can substantially improve specialist-produced pixel-level outputs.

Despite these advances, both paradigms remain centered on obtaining or improving specialist-produced outputs, leaving three reliability issues unresolved.
First, the reasoning-derived proposal is typically consumed as a tool prompt rather than preserved as an explicit candidate for post-tool comparison and fallback.
Second, disagreement is handled through execution or correction rather than attribution, without determining whether it arises from model error, specialist failure, or insufficient visual support.
Third, existing pipelines commonly assume that the queried evidence is present and therefore tend to produce a non-empty output without a principled mechanism for suppressing unsupported localization.
These issues reflect the asymmetric roles and failure modes of the two components: the generalist reasoner interprets the query and proposes coarse evidence, whereas the specialist tool performs prompt-conditioned spatial refinement.
Consequently, \emph{a precise-looking specialist mask may still be less reliable than the retained model-side region, exposing the need for a reliability layer for reconciling model-side and tool-side evidence before final commitment}.

We define this reliability challenge as \emph{model-tool arbitration}: determining how a generalist multimodal reasoner should interpret and act upon the response of a specialist vision tool before committing to localized evidence.
We decompose model-tool arbitration into three requirements:
\textbf{\textit{Model Proposal Preservation}} retains the reasoning-derived spatial proposal as an explicit model-side state after tool invocation.
\textbf{\textit{Disagreement Attribution}} assesses whether a discrepancy is more consistent with model error, tool failure, or insufficient visual support.
\textbf{\textit{Selective Enactment}} determines whether to commit the current specialist mask, revise the proposal and re-invoke the specialist tool, fall back to the retained model-side region, or suppress the localization output.
Unlike direct tool execution, arbitration does not automatically commit the specialist response; unlike iterative tool operation, it does not automatically interpret each detected discrepancy as a need for another tool invocation.

To address this challenge, we propose \textbf{DELVE}, short for \textbf{D}eliberative \textbf{E}vidence \textbf{L}ocalization, \textbf{V}erification, and \textbf{E}nactment, a framework for learning model-tool arbitration in medical reasoning localization.
DELVE retains the model-side spatial proposal, invokes a specialist vision tool, converts the specialist response into compact spatial, quality, and model-tool consistency observations, and returns both the retained proposal and the structured tool observation to the multimodal reasoner for disagreement-aware arbitration.
Under model-tool agreement, \textsc{Keep} commits the current specialist mask.
Under recoverable disagreement, \textsc{Refine} performs tool-informed reproposal and re-invokes the specialist tool with the revised proposal to obtain a refined specialist mask.
When the specialist response is unreliable, \textsc{Override} rejects it and commits the retained model-side region.
When the requested evidence is insufficiently supported, \textsc{Abstain} returns no localized evidence.
These action-conditioned enactments preserve the native strengths of both evidence sources: specialist masks provide fine-grained realization when trustworthy, whereas the retained model proposal provides a fallback when the specialist response should not be committed.

Learning arbitration requires supervision over how model-side and tool-side evidence should influence the final decision.
We therefore construct \textbf{DELVE-Traj} from a mixture of recorded model-tool interactions and controlled trajectories, using ground truth only offline to compare candidate evidence and derive arbitration supervision.
Unified Deliberation Distillation first teaches proposal generation, observation interpretation, and structured action selection.
Arbitration-Aware Reinforcement Learning then optimizes whether the selected action produces reliable final evidence.
We further introduce \textbf{MedArbLoc-Bench} to evaluate unified localization reliability across heterogeneous outputs, native mask quality when specialist masks are enacted, and action-level arbitration correctness.
Experiments show that DELVE improves localization reliability by preserving model-side evidence and learning when to accept specialist output, revise the proposal, fall back to the model-side region, or abstain. Our contributions are:

\begin{itemize}
    \item We formulate \emph{model-tool arbitration} for medical reasoning localization, focusing on how a generalist reasoner should reconcile its retained spatial proposal with a potentially unreliable specialist response before producing the final evidence.

    \item We propose \textbf{DELVE}, an arbitration framework with four actions: accepting the current specialist mask, revising the proposal and re-invoking the specialist, falling back to the model-side region, or returning no evidence.

    \item We construct \textbf{DELVE-Traj} from recorded model-tool interactions and controlled trajectories, and develop a two-stage paradigm combining Unified Deliberation Distillation and Arbitration-Aware Reinforcement Learning. We introduce \textbf{MedArbLoc-Bench} to evaluate unified localization reliability, native mask quality, arbitration behavior, and evidence absence.
\end{itemize}

\begin{figure*}[t]
\centering
\includegraphics[width=0.98\textwidth, height=7.6cm]{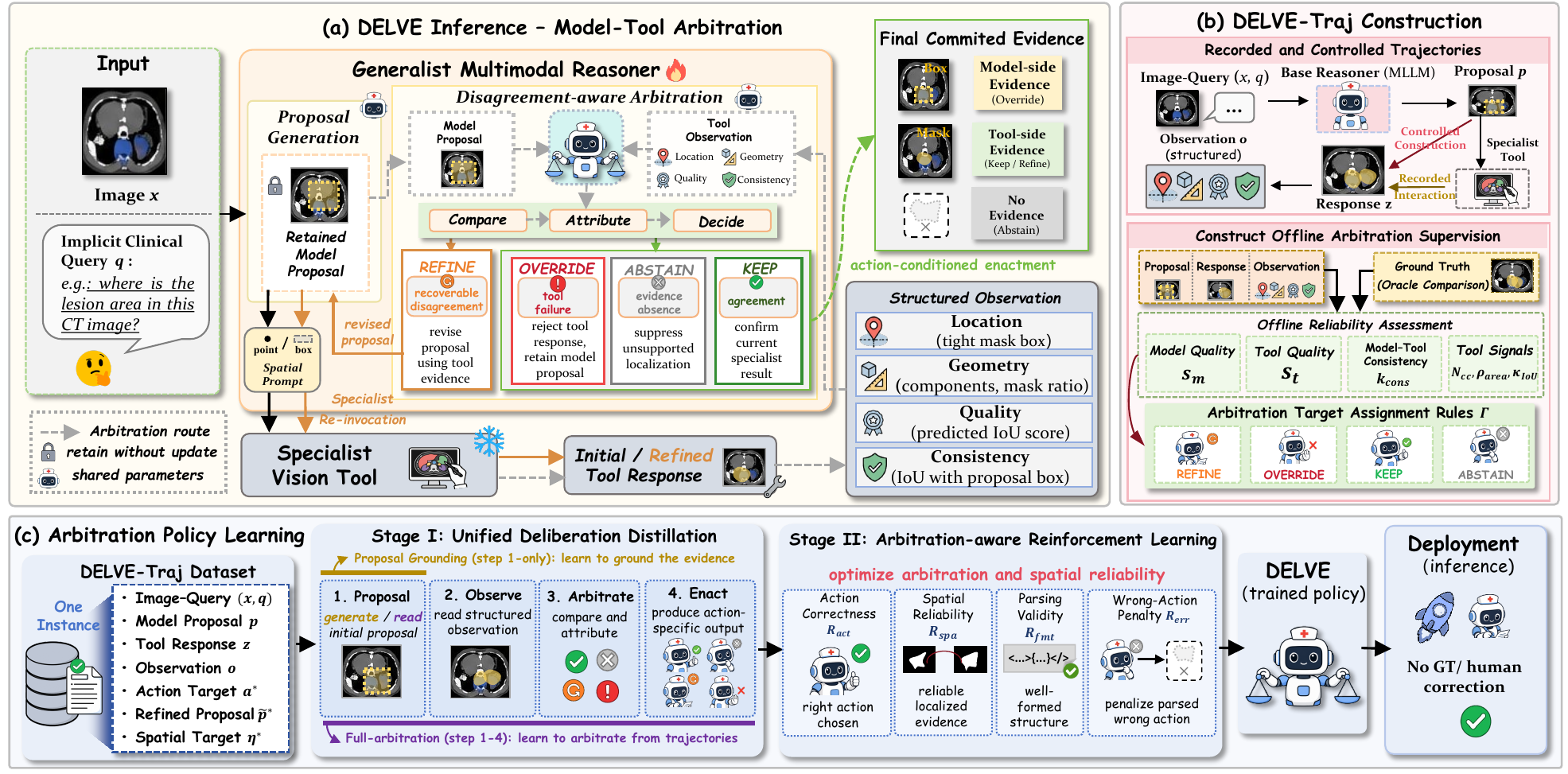}
\caption{
\textbf{Overview of DELVE.}
(a) Model-tool arbitration with proposal preservation, structured specialist observation, and selective evidence enactment.
(b) DELVE-Traj construction with offline arbitration supervision.
(c) Two-stage training with Unified Deliberation Distillation and Arbitration-Aware Reinforcement Learning.
}
\label{fig:delve-framework}
\end{figure*}

\section{Related Work}

\paragraph{Medical Reasoning Localization.}
Medical visual grounding builds on medical vision-language pre-training that aligns images and reports for recognition, retrieval, phrase grounding, and weakly supervised localization \cite{huang2021gloria,boecking2022biovil,wu2023medklip}.
Radiologist-verified grounding annotations have been introduced for chest X-rays, while report-level grounding has also been extended to 3D CT images \cite{boecking2024mscxr,ichinose2023visualgroundingct}.
Beyond explicit grounding, reasoning segmentation translates complex or implicit instructions into pixel-level outputs through segmentation tokens, mask decoders, or reinforcement learning \cite{lai2024lisa,ren2024pixellm,liu2025segzero}.
Medical reasoning-localization methods further combine clinical reasoning with mask prediction or downstream specialist localization \cite{huang2025medsegr,polamreddy2026cgreasoner,yan2026medreasoner}. MedPLIB and MIMO study biomedical pixel-level grounding \cite{huang2025medplib,chen2025mimo}.

\paragraph{Model-tool Interaction and Specialist Localization.}
Interactive promptable segmentation models provide specialist localization through geometric prompts, with SAM and MedSAM variants supporting general and medical images \cite{kirillov2023segment,ma2024medsam,ma2025medsam2,cheng2025interactive}.
General model-tool systems enable language models to select, compose, or execute external tools for multimodal reasoning \cite{shen2023hugginggpt,gupta2023visprog,lu2023chameleon}.
Visual and medical agents further explore iterative tool interaction, prompt generation, and feedback-driven correction \cite{lu2026vistar1,jiang2026ibisagent,liu2026medsamagent}.

\section{Method}

\subsection{Task Formulation and Framework Overview}
\label{sec:formulation-overview}

\paragraph{Medical reasoning localization.}

Given a medical image $\mathbf{x}$ and an implicit clinical query $q$, medical reasoning localization requires a model to infer the requested clinical evidence and identify where it is visually supported in the image:
\begin{equation}
    \hat{\mathbf{y}}
    =
    f(\mathbf{x},q),
    \qquad
    \hat{\mathbf{y}}
    \in
        \mathcal{Y}_{\mathrm{mask}}
        \cup
        \mathcal{Y}_{\mathrm{reg}}
    \cup
    \{\varnothing\},
    \label{eq:task-formulation}
\end{equation}
where $\mathcal{Y}_{\mathrm{mask}}$ denotes dense segmentation masks, $\mathcal{Y}_{\mathrm{reg}}$ denotes localized regions, and $\varnothing$ indicates that no sufficiently supported evidence is found. 

\paragraph{Overview of DELVE.}

As shown in Figure~\ref{fig:delve-framework}, DELVE introduces a reliability layer between a generalist multimodal reasoner and a specialist vision tool.
The reasoner generates and retains a model-side proposal, invokes the specialist tool, and interprets its response through deployment-available spatial, quality, and model-tool consistency observations.

\subsection{Model-Tool Arbitration}
\label{sec:model-tool-arbitration}

\paragraph{Evidence Proposal Generation and Preservation.}

The generalist multimodal reasoner generates a model-side spatial proposal for the requested clinical evidence:
\begin{equation}
    \mathbf{p}
    =
    \mathcal{R}_{\theta}^{\mathrm{prop}}
    \left(
        \mathbf{x},
        q
    \right),
    \qquad
    \mathbf{p}
    \in
    \mathcal{Y}_{\mathrm{reg}}\cup \{\varnothing\},
    \label{eq:proposal-generation}
\end{equation}
where $p$ contains a bounding-box proposal and an optional evidence label, or is empty when no valid spatial proposal is produced.
Rather than being discarded after tool invocation, the initial proposal $\mathbf{p}$ is retained as explicit model-side evidence for disagreement comparison, tool-informed reproposal, and model-side fallback.

\paragraph{Specialist Tool Invocation and Observation.}

The proposal $\mathbf{p}$ is converted into a compatible spatial prompt $\boldsymbol{\rho}$ via the prompt-construction operator $\Pi(\cdot)$, which maps $\mathbf{p}$ into the input format required by different specialist tools $\mathcal{S}$ (e.g., box or point prompts):
\begin{equation}
\boldsymbol{\rho}
=
\Pi(\mathbf{p}),
\qquad
\mathbf{z}
=
\mathcal{S}(\mathbf{x},\boldsymbol{\rho}), \qquad p\neq\varnothing,
\end{equation}
where $\mathbf{z}$ denotes the raw specialist response. When $p=\varnothing$, specialist invocation is skipped and the corresponding tool observation is represented by a null observation. In our implementation, $\mathcal{S}$ is instantiated as a frozen MedSAM2 model~\cite{ma2025medsam2}, and $\mathbf{z}$  contains a predicted mask and its predicted-IoU score.
DELVE converts the raw response into a structured tool observation $\mathbf{o}$ with four components:
\begin{equation}
\mathbf{o}
=
\Phi(\mathbf{p},\mathbf{z})
=
\left(
\mathbf{o}^{\mathrm{loc}},
\mathbf{o}^{\mathrm{geo}},
\mathbf{o}^{\mathrm{qual}},
\mathbf{o}^{\mathrm{cons}}
\right),
\end{equation}
where $\mathbf{o}^{\mathrm{loc}}$ encodes the normalized tight box of the predicted mask, $\mathbf{o}^{\mathrm{geo}}$ records its connected-component count and image-relative area, $\mathbf{o}^{\mathrm{qual}}$ contains tool-provided quality signals, and $\mathbf{o}^{\mathrm{cons}}$ measures box-level overlap between the retained proposal and the tool-derived region.
At deployment and in online evaluation, all observation components are computed from available information without access to ground truth. 
The specialist response is therefore treated as a candidate source of localized evidence rather than an authoritative final output.

\paragraph{Disagreement-Aware Arbitration.}

After receiving the structured tool observation, the same generalist multimodal reasoner performs disagreement-aware arbitration:
\begin{equation}
\left(
a,\widetilde{\mathbf{p}}
\right)
=
\mathcal{R}_{\theta}^{\mathrm{arb}}
\left(
\mathbf{x},q,\mathbf{p},\mathbf{o}
\right),
\qquad
a\in\mathcal{A},
\end{equation}
where $\mathcal{A}=\{\textsc{Keep},\textsc{Refine},\textsc{Override},\textsc{Abstain}\}$, and $\widetilde{\mathbf{p}}\in\mathcal{Y}_{\mathrm{reg}}$ denotes the predicted revised proposal produced only when $a=\textsc{Refine}$.
\textsc{Keep} is selected when the current specialist response is sufficiently reliable and consistent with the retained model proposal.
\textsc{Refine} is selected when the observed disagreement appears recoverable through proposal revision and another specialist invocation.
\textsc{Override} is selected when the specialist response appears less reliable than the retained model proposal, causing the system to fall back to the model-side region.
\textsc{Abstain} returns no localization when neither source provides sufficient visual support for the requested evidence.

\paragraph{Selective Enactment.}

The selected arbitration action is deterministically converted into committed localized evidence:
\begin{equation}
\begin{aligned}
\hat{\mathbf{y}}
&=
\mathcal{E}
\left(
a,\mathbf{x},\mathbf{p},\mathbf{z},\widetilde{\mathbf{p}}
\right)\\
&=
\begin{cases}
\operatorname{mask}(\mathbf{z}),
& \textsc{Keep},\\
\operatorname{mask}\left(
\mathcal{S}\left(
\mathbf{x},\Pi(\widetilde{\mathbf{p}})
\right)
\right),
& \textsc{Refine},\\
\operatorname{reg}(\mathbf{p}),
& \textsc{Override},\\
\varnothing,
& \textsc{Abstain}.
\end{cases}
\end{aligned}
\end{equation}

Here, $\operatorname{mask}(\cdot)$ extracts a specialist-produced mask, while $\operatorname{reg}(\mathbf{p})$ denotes the region represented by the retained model proposal.
The specialist re-invocation under \textsc{Refine} completes action-conditioned enactment and does not trigger another arbitration round.
This mapping preserves the native output type of the selected evidence source: specialist evidence is represented as a mask, whereas model-side fallback is represented as a region.

\subsection{DELVE-Traj Construction}
\label{sec:trajectory-construction}

DELVE-Traj constructs supervision from recorded proposal-tool interactions and controlled trajectories.

\paragraph{Trajectory Collection and Construction.}
For recorded model-tool interactions, the reasoner produces a model-side proposal $p$ and invokes the same specialist vision tool used at deployment, yielding a response $z$.
The observation function $\Phi$ converts the response into the deployment-compatible observation $o$.
These interactions retain proposal errors, specialist errors, and model-tool discrepancies produced by the deployment components.
Controlled trajectories follow the same schema to improve coverage of underrepresented arbitration conditions.

\paragraph{Offline Arbitration Supervision.}

During offline trajectory construction, we additionally compare the model-side and tool-side evidence with ground truth to derive arbitration supervision.
For evidence-present samples, $\mathbf{y}^{*}$ denotes the ground-truth mask and $\mathbf{b}^{*}=b(\mathbf{y}^{*})$ denotes its tight support box.
To assess the localization quality of model-side and tool-side evidence, we define two separate metrics as:
\begin{equation}
s_{\mathrm{m}}
=
\operatorname{IoU}
\left(
\operatorname{reg}(\mathbf{p}),
\mathbf{b}^{*}
\right),
s_{\mathrm{t}}
=
\operatorname{IoU}
\left(
b
\left(
\operatorname{mask}(\mathbf{z})
\right),
\mathbf{b}^{*}
\right),
\label{eq:oracle-spatial-quality}
\end{equation}
where $b$ maps a mask to its tight support box.
For evidence-absent samples, we set $s_{\mathrm{m}}=s_{\mathrm{t}}=0$.
We further use the model-tool consistency and tool-reliability signals:
\begin{equation}
\kappa_{\mathrm{cons}}
=
\operatorname{IoU}
\left(
\operatorname{reg}(\mathbf{p}),
b
\left(
\operatorname{mask}(\mathbf{z})
\right)
\right),
\mathbf{v}
=
\left[
n_{\mathrm{cc}},
\rho_{\mathrm{area}},
\kappa_{\mathrm{IoU}}
\right],
\label{eq:offline-reliability-signals}
\end{equation}
where $n_{\mathrm{cc}}$ denotes the connected-component count, $\rho_{\mathrm{area}}$ denotes the image-relative mask area, and $\kappa_{\mathrm{IoU}}$ denotes the specialist-predicted IoU score.
The target action is assigned by a deterministic arbitration-target assignment rule set $\Gamma$:
\begin{equation}
a^{*}
=
\Gamma
\left(
s_{\mathrm{m}},
s_{\mathrm{t}},
\kappa_{\mathrm{cons}},
\mathbf{v}
\right).
\label{eq:target-action-assignment}
\end{equation}

These rules are mutually exclusive and parameterized by thresholds selected on the validation split and fixed before trajectory generation. The principal branches and fixed thresholds are given in Supplement C.3--C.4.
For trajectories assigned to \textsc{Refine}, we additionally construct an offline revised-proposal target $\widetilde{\mathbf{p}}^{*}$ from the ground-truth support to supervise the prediction of $\widetilde{\mathbf{p}}$.
The action-conditioned enactment target is:
\begin{equation}
\eta^{*}
=
\begin{cases}
\mathbf{y}^{*},
& a^{*}\in\{\textsc{Keep},\textsc{Refine}\},\\
\mathbf{b}^{*},
& a^{*}=\textsc{Override},\\
\varnothing,
& a^{*}=\textsc{Abstain}.
\end{cases}
\label{eq:target-spatial-supervision}
\end{equation}

The offline target $\widetilde{\mathbf{p}}^{*}$ supervises prediction of the intermediate revised proposal $\widetilde{\mathbf{p}}$ under \textsc{Refine}, whereas $\eta^{*}$ specifies the target for the final committed evidence.
All oracle quantities are used only during offline trajectory construction and are never exposed to the deployed policy.

\subsection{Two-stage Arbitration Policy Learning}

\paragraph{Unified Deliberation Distillation.}

Before reinforcement learning, the base model must learn the output protocol and the relationships among proposal generation, specialist observation, and arbitration action.
The Unified Deliberation Distillation (UDD) stage therefore unifies two complementary supervised formats derived from DELVE-Traj: proposal grounding and full arbitration.
Proposal-grounding examples take only $(\mathbf{x},q)$ as input and supervise generation of the model-side proposal.
Full-arbitration examples additionally provide the retained proposal $p$ and structured observation $o$, and supervise a structured response containing the compare--attribute--decide rationale and the target action $a^*$, together with a revised proposal $\widetilde{\mathbf{p}}^{*}$ only when $a^*=\textsc{Refine}$.
The spatial target $\eta^{*}$ is not included in the generated response and is reserved for action-conditioned spatial optimization in the second stage.
For either format, $\mathbf{h}_{i}$ denotes the corresponding input context and $\mathbf{u}_{i}^{*}$ denotes its target response.
We optimize the supervised loss as:
\begin{equation}
\mathcal{L}_{\mathrm{UDD}}
=
-\frac{1}{N}
{\textstyle\sum}_{i=1}^{N}
\log \pi_{\theta}
\left(
\mathbf{u}_{i}^{*}
\mid
\mathbf{h}_{i}
\right).
\end{equation}

\paragraph{Arbitration-Aware Reinforcement Learning.}
Although UDD teaches the arbitration protocol, token-level supervision does not directly optimize the spatial quality of the action-conditioned output.
The Arbitration-Aware Reinforcement Learning (AARL) stage therefore optimizes the distilled policy on full-arbitration contexts using a reward that combines action correctness, enacted-evidence quality, format validity, and an explicit penalty when a validly parsed action is incorrect:
\begin{equation}
R
=
0.55R_{\mathrm{act}}
+
0.35R_{\mathrm{spa}}
+
0.10R_{\mathrm{fmt}}
+
0.60R_{\mathrm{err}},
\label{eq:aarl-reward}
\end{equation}
where $R_{\mathrm{act}}=\mathbb{I}[a=a^{*}]$, $R_{\mathrm{fmt}}$ indicates whether a valid \texttt{<action>} tag can be parsed, and $R_{\mathrm{err}}=-\mathbb{I}[R_{\mathrm{fmt}}=1 \land a\neq a^{*}]$.
The spatial-reliability reward uses the sampled action $a$, including when $a\ne a^*$:
\begin{equation}
R_{\mathrm{spa}}=
\begin{cases}
\operatorname{IoU}_{\mathrm{mask}}(\hat{\mathbf{y}},\mathbf{y}^{*}),
& a\in\{\textsc{Keep},\textsc{Refine}\},\\
\operatorname{IoU}_{\mathrm{box}}(\hat{\mathbf{y}},\mathbf{b}^{*}),
& a=\textsc{Override},\\
\mathbb{I}[\hat{\mathbf{y}}=\varnothing],
& a=\textsc{Abstain},\ \eta^{*}=\varnothing,\\
0,
& \text{otherwise}.
\end{cases}
\end{equation}
where $\operatorname{IoU}(\cdot)$ denotes mask IoU for \textsc{Keep} and \textsc{Refine}, and box IoU for \textsc{Override}. The references are the original annotated mask and support box, irrespective of the target action; overlaps are zero for an absent target or empty prediction. Invalid parses receive total reward zero (approximately $0.15\%$ of outputs), whereas valid wrong actions score $-0.50$ to $-0.15$ (Supplement D.2).
The policy is initialized from the distilled checkpoint and optimized with Group Relative Policy Optimization (GRPO) \cite{shao2024deepseekmath}.
At deployment, DELVE takes only the image and query as external inputs, while the retained proposal and specialist observation are generated online without ground truth or human correction.

\section{Experiments}
\label{sec:experiments}

\subsection{Experimental Setup}
\label{sec:exp-setup}

\paragraph{Benchmark.}
We evaluate all methods on \textbf{MedArbLoc-Bench}, which contains 2,000 evidence-present samples and 214 evidence-absent samples.
The evidence-present set is evenly distributed across eight modalities: CT, MR, X-ray, ultrasound, fundus photography, dermoscopy, histopathology, and endoscopy.
Each sample pairs a medical image with an implicit clinical query specified through clinical, visual, spatial, or functional cues rather than an explicit target name.
For controlled condition-specific analysis, the evidence-present samples are assigned to 672 agreement, 664 recoverable-disagreement, and 664 specialist-failure configurations using GT-derived proposal/tool-box proxies and quality signals (Supplement Table~A4). These inputs enter the arbiter in a separate diagnostic run; Overall results use GT-free online proposals, specialist masks, and observations. The tool-box proxy is not the scored mask: \Keep{} and \Refine{} enact actual specialist masks.
MedArbLoc-Bench is held out from DELVE-Traj, and all assignment thresholds and policy hyperparameters are determined using only the DELVE-Traj training and validation splits. Images from over 110 public datasets were pooled before path-level splitting. Annotation-grounded LLM queries follow the same procedure in training and test, and all baselines receive the same test queries. The 214 absence cases comprise 150 target-removal edits and 64 question--image mismatches.

\paragraph{Evaluation Protocol.}

For unified evaluation across native outputs, we define the canonical support mapping:
\begin{equation}
    \mathcal{B}
    \left(
        \hat{\mathbf{y}}
    \right)
    =
    \begin{cases}
        \operatorname{TightBox}
        \left(
            \hat{\mathbf{y}}
        \right),
        & \hat{\mathbf{y}}\in\mathcal{Y}_{\mathrm{mask}},\\
        \hat{\mathbf{y}},
        & \hat{\mathbf{y}}\in\mathcal{Y}_{\mathrm{reg}},\\
        \varnothing,
        & \hat{\mathbf{y}}=\varnothing.
    \end{cases}
    \label{eq:canonical-support-mapping}
\end{equation}

On evidence-present samples, we report Localization IoU (\textbf{Loc.\ IoU}) and Localization Accuracy@0.5 (\textbf{Acc.@0.5}) between $\mathcal{B}(\hat{\mathbf{y}})$ and the ground-truth support box; on evidence-absent samples, we report Absence Accuracy (\textbf{Abs. Acc.}).
To evaluate pixel-level realization, we report \textbf{Mask IoU} and \textbf{Mask Dice} on the fixed agreement and recoverable-disagreement subsets, assigning zero mask score to region or empty outputs on these subsets.
For DELVE and controlled interaction policies, we additionally report Action Macro-F1 and condition-specific Localization IoU on controlled diagnostics, and average specialist-tool calls in online evaluation.

\begin{table*}[t]
\centering
\caption{
Unified localization on MedArbLoc-Bench.
Masks are mapped to tight support boxes, while region outputs are retained directly.
Model Params.\ denotes the parameter count of the primary model, excluding external frozen specialist tools.
Calls denotes the average number of specialist-tool invocations over evidence-present samples. ``--'' indicates that no external specialist tool is used.
Bold and underlined values denote the best and second-best results in each performance column, respectively.
}
\label{tab:main-localization}
\scriptsize
\begingroup
\renewcommand{\arraystretch}{0.84}
\setlength{\tabcolsep}{2.15pt}
\resizebox{\textwidth}{!}{
\begin{tabular}{lccccccccccccc}
\toprule
& & &
\multicolumn{3}{c}{\textbf{Overall Reliability}}
& \multicolumn{8}{c}{\textbf{Modality-wise Loc. IoU}} \\
\cmidrule(lr){4-6}
\cmidrule(lr){7-14}
Method
& Params.
& Calls $\downarrow$
& Loc.\ IoU $\uparrow$
& Acc.@0.5 $\uparrow$
& Abs.\ Acc.\ $\uparrow$
& CT
& Derm.
& Endo.
& Fundus
& Histo.
& MR
& US
& X-ray \\
\midrule

Lingshu-7B~\cite{xu2025lingshu}
& 8.3B
& --
& 0.144
& 0.087
& 0.519
& 0.157
& 0.099
& 0.157
& 0.230
& 0.008
& 0.173
& 0.261
& 0.066 \\

MedGemma-4B~\cite{sellergren2025medgemma}
& 4.3B
& --
& 0.086
& 0.031
& 0.509
& 0.052
& 0.189
& 0.028
& 0.121
& 0.003
& 0.108
& 0.148
& 0.040 \\

Qwen2.5-VL-7B~\cite{bai2025qwen25vl}
& 8.3B
& --
& 0.047
& 0.021
& 0.706
& 0.015
& 0.061
& 0.106
& 0.117
& 0.006
& 0.013
& 0.016
& 0.044 \\

InternVL3-8B~\cite{zhu2025internvl3}
& 7.9B
& --
& 0.027
& 0.009
& \underline{0.865}
& 0.030
& 0.029
& 0.009
& 0.018
& 0.001
& 0.035
& 0.070
& 0.027 \\

MedReasoner-7B~\cite{yan2026medreasoner}
& 8.3B
& --
& 0.138
& 0.083
& 0.467
& 0.170
& 0.103
& 0.230
& 0.261
& \underline{0.012}
& 0.088
& 0.159
& 0.088 \\

\midrule

LISA~\cite{lai2024lisa}
& 7.6B
& --
& 0.204
& 0.124
& 0.005
& 0.093
& 0.450
& 0.310
& 0.369
& 0.006
& 0.131
& 0.150
& 0.119 \\

Seg-Zero~\cite{liu2025segzero}
& 8.3B
& --
& 0.100
& 0.070
& 0.005
& 0.066
& 0.188
& 0.127
& 0.150
& 0.002
& 0.096
& 0.110
& 0.063 \\

PRS-Med~\cite{trinh2025prsmed}
& 7.3B
& --
& 0.257
& 0.214
& 0.000
& 0.138
& \underline{0.583}
& 0.320
& 0.329
& 0.004
& 0.220
& 0.307
& 0.152 \\

\midrule

IBISAgent~\cite{jiang2026ibisagent}
& 8.3B
& 3.98
& 0.225
& 0.170
& 0.098
& 0.110
& 0.527
& 0.307
& 0.274
& 0.003
& 0.202
& 0.233
& 0.142 \\

MedSAM-Agent~\cite{liu2026medsamagent}
& 8.0B
& 1.35
& 0.259
& 0.257
& 0.005
& 0.224
& 0.508
& 0.504
& 0.357
& 0.001
& 0.178
& 0.248
& 0.050 \\

MedSAM-3 Agent~\cite{liu2025medsam3}
& N/A
& 1.88
& \underline{0.430}
& \underline{0.468}
& 0.150
& \underline{0.468}
& \textbf{0.593}
& \textbf{0.642}
& \underline{0.464}
& 0.009
& \underline{0.459}
& \underline{0.413}
& \underline{0.395} \\

\midrule

\textbf{DELVE (Ours)}
& 8.3B
& 1.10
& \textbf{0.572}
& \textbf{0.611}
& \textbf{0.930}
& \textbf{0.657}
& 0.535
& \underline{0.517}
& \textbf{0.483}
& \textbf{0.569} %
& \textbf{0.599}
& \textbf{0.621}
& \textbf{0.596} \\

\bottomrule
\end{tabular}
}
\endgroup
\end{table*}

\paragraph{Compared Methods.}

We compare DELVE with three categories of baselines under the unified localization protocol.
\textbf{Direct MLLM Grounding} evaluates the native region proposals generated by Lingshu-7B~\cite{xu2025lingshu}, MedGemma-4B~\cite{sellergren2025medgemma}, Qwen2.5-VL-7B~\cite{bai2025qwen25vl}, InternVL3-8B~\cite{zhu2025internvl3}, and MedReasoner-7B~\cite{yan2026medreasoner}.
\textbf{Reasoning Segmentation} uses their native reasoning-to-mask pipelines, including LISA~\cite{lai2024lisa}, Seg-Zero~\cite{liu2025segzero}, and PRS-Med~\cite{trinh2025prsmed}.
\textbf{Agentic Segmentation} interacts with specialist tools through iterative spatial actions, including IBISAgent~\cite{jiang2026ibisagent}, MedSAM-Agent~\cite{liu2026medsamagent}, and MedSAM-3 Agent~\cite{liu2025medsam3}. All compared methods use their released or officially specified checkpoints, prompts, and inference workflows.
For agentic methods, we follow their method-specific interaction protocols. MedSAM-3 Agent uses the proprietary Gemini 3 Pro ~\cite{doshi2025gemini3pro} reported in its original implementation.

\paragraph{Implementation Details.}

DELVE employs Lingshu-7B ~\cite{xu2025lingshu} as the generalist reasoner and a locally deployed MedSAM2 as the specialist vision tool.
Only LoRA adapters of the generalist reasoner are optimized during two training stages, while the specialist tool remains frozen throughout training and inference. 

\subsection{Main Comparison}
\label{sec:main-comparison}

\begin{table}[t]
\centering
\caption{
Native mask realization across the strongest localization baselines in Table 1 and cross-tool generalization on the agreement and recoverable-disagreement subsets.
}
\label{tab:native-mask}
\scriptsize
\begingroup
\renewcommand{\arraystretch}{0.88}
\setlength{\tabcolsep}{3.0pt}
\resizebox{\columnwidth}{!}{
\begin{tabular}{lcccc}
\toprule
& \multicolumn{2}{c}{\textbf{Agreement}}
& \multicolumn{2}{c}{\textbf{Recoverable}} \\
\cmidrule(lr){2-3}
\cmidrule(lr){4-5}
Method
& Mask IoU
& Dice
& Mask IoU
& Dice \\
\midrule
Lingshu-7B + MedSAM2
& 0.156
& 0.217
& 0.154
& 0.214 \\
PRS-Med
& 0.157
& 0.214
& 0.175
& 0.234 \\
MedSAM-3 Agent
& 0.175
& 0.233
& 0.172
& 0.229 \\
\midrule
\textbf{DELVE} + MedSAM2
& 0.282
& 0.354
& \textbf{0.276}
& \textbf{0.348} \\

\textbf{DELVE} + MedSAM3
& \textbf{0.307}
& \textbf{0.376}
& \underline{0.271}
& 0.328 \\

\textbf{DELVE} + IMIS-Net
& \underline{0.294}
& \underline{0.367}
& 0.261
& \underline{0.331} \\
\bottomrule
\end{tabular}
}
\endgroup
\end{table}

\paragraph{Overall Performance.}

Table~\ref{tab:main-localization} shows that direct MLLM grounding provides limited localization, while reasoning-segmentation methods generally improve spatial recovery but exhibit almost no ability to suppress absent evidence.
Agentic segmentation further improves localization through specialist interaction.
MedSAM-3 Agent provides the strongest baseline in this category but still exhibits limited evidence-absence handling.
DELVE achieves the best overall reliability, outperforming the strongest localization baseline by 0.142 in Localization IoU while maintaining robust evidence-absence handling.
It requires only 1.10 specialist calls per sample, which is consistent with the intended role of selective arbitration rather than frequent tool interaction.

\paragraph{Native Mask Realization.}

Table~\ref{tab:native-mask} evaluates native pixel-level mask quality on fixed agreement and recoverable-disagreement subsets where mask outputs are expected.
Across both conditions, all DELVE variants outperform the strongest localization baselines in Mask IoU and Dice.
These results show that DELVE's gains are not limited to the representation-neutral box-level evaluation and also extend to native mask outputs.

\subsection{Exploration Analysis}
\label{sec:exploration-analysis}

\begin{table}[t]
\centering
\caption{
Ablation study on MedArbLoc-Bench.
Mask Real.\ denotes the macro-average Mask IoU over the fixed agreement and recoverable-disagreement subsets in Table~\ref{tab:native-mask}, using MedSAM2 as the default specialist. Action F1 denotes macro-F1 over the four actions.
}
\label{tab:ablation}
\scriptsize
\begingroup
\renewcommand{\arraystretch}{0.88}
\setlength{\tabcolsep}{3.2pt}
\resizebox{\columnwidth}{!}{
\begin{tabular}{lcccc}
\toprule
Variant
& Loc.\ IoU
& Mask Real.
& Action F1
& Abs.\ Acc. \\
\midrule

AARL Stage Only
& 0.386
& 0.192
& 0.478
& 0.836 \\

UDD Stage Only
& 0.489
& 0.242
& 0.635
& 0.902 \\

\midrule

w/o Proposal Preservation
& 0.509
& 0.269
& 0.661
& 0.916 \\

w/o Structured Tool Observation
& 0.463
& 0.231
& 0.592
& 0.907 \\

w/o Enactment Supervision
& 0.524
& 0.242
& 0.711
& 0.921 \\

w/o Absence Supervision
& 0.565
& 0.278
& 0.703
& 0.612 \\

\midrule

\textbf{DELVE}
& \textbf{0.572}
& \textbf{0.279}
& \textbf{0.742}
& \textbf{0.930} \\

\bottomrule
\end{tabular}
}
\endgroup
\end{table}

\begin{figure*}[t]
\centering
\includegraphics[width=\textwidth, height=6.5cm]{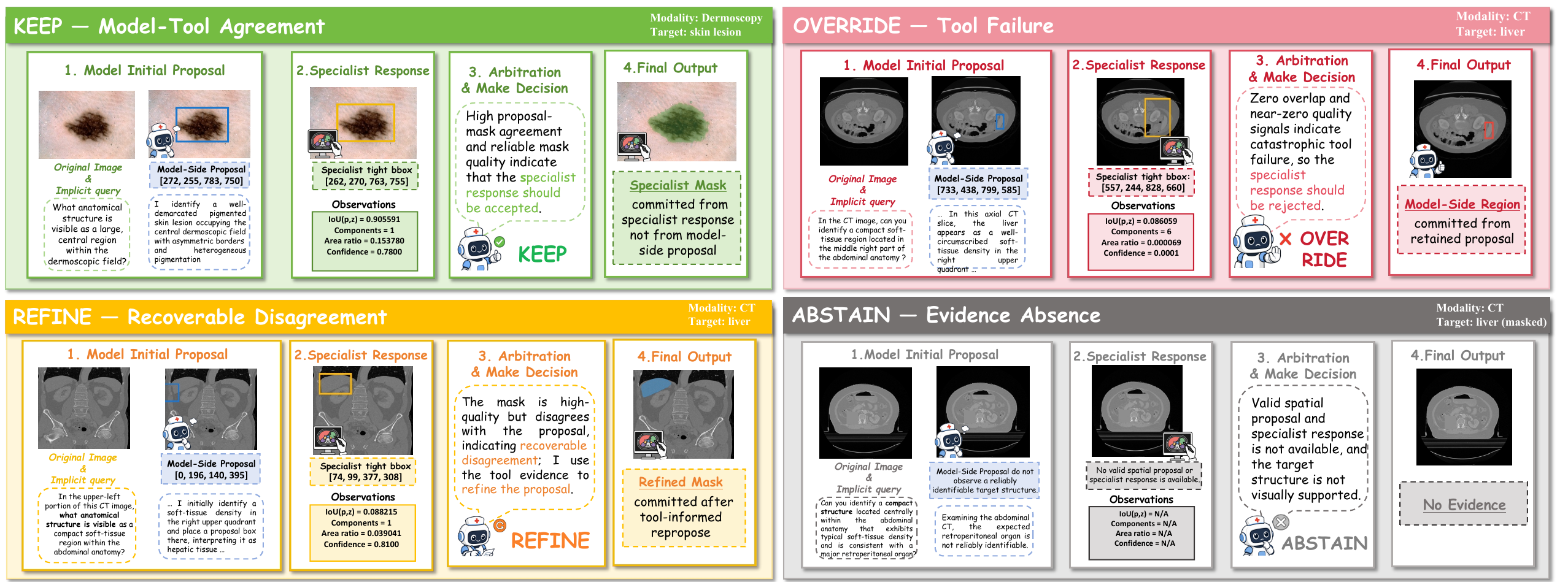}
\caption{
Qualitative arbitration trajectories of DELVE.
The four panels show the retained model proposal, specialist response, structured observation, arbitration rationale, selected action, and final committed evidence for four actions.
}
\label{fig:qualitative}
\end{figure*}

\paragraph{Cross-tool Generalization.}

Table~\ref{tab:native-mask} further evaluates DELVE with MedSAM2, MedSAM3, and IMIS-Net as alternative specialist tools. The specialist backend is replaced at inference time without retraining or adapting the arbitration policy. Each backend reruns specialist invocation and rebuilds its structured observation before arbitration.
All three variants retain clear gains over the strongest baselines, while MedSAM3 performs best under agreement and MedSAM2 performs best under recoverable disagreement.

\paragraph{Ablation Studies.}

Table~\ref{tab:ablation} evaluates the two training stages and four key components of DELVE.
UDD Stage Only outperforms AARL Stage Only, showing that supervised initialization provides a stronger starting point for arbitration learning.
The complete model further benefits from reliability-oriented reinforcement learning, which builds on this initialization to improve arbitration decisions and the spatial quality of action-conditioned evidence.
Removing proposal preservation reduces localization and action prediction, whereas removing structured tool observation causes the broadest degradation across Localization IoU, mask realization, and Action F1.
Without enactment supervision, action prediction remains strong but localization and mask realization decline, showing that correct arbitration does not guarantee action-compatible evidence.
Removing absence supervision largely preserves localization and mask realization but sharply reduces Absence Accuracy, supporting its role in unsupported-output suppression.

\begin{table}[t]
\centering
\caption{Inference-policy comparison: Overall, Abs. Acc., and Calls are online; condition columns use separate controlled diagnostics.}
\label{tab:controlled-policy}
\scriptsize
\begingroup
\renewcommand{\arraystretch}{0.88}
\setlength{\tabcolsep}{2.7pt}
\resizebox{\columnwidth}{!}{
\begin{tabular}{lcccccc}
\toprule
Policy
& Overall
& Agree.
& Recov.
& Tool Fail.
& Abs.\ Acc.
& Calls $\downarrow$ \\
& Loc.\ IoU
& Loc.\ IoU
& Loc.\ IoU
& Loc.\ IoU
& & \\
\midrule

Trained Proposal Only
& 0.431
& 0.552
& 0.188
& \textbf{0.781}
& 0.299
& 0.00 \\

Direct Tool Execution
& 0.486
& \textbf{0.876}
& 0.344
& 0.112
& 0.299
& 1.00 \\

Rule-based Gating
& \underline{0.512}
& 0.804
& \underline{0.402}
& 0.176
& \underline{0.846}
& 1.00 \\

\textbf{DELVE}
& \textbf{0.572}
& \underline{0.814}
& \textbf{0.548}
& \underline{0.768}
& \textbf{0.930}
& 1.10 \\

\bottomrule
\end{tabular}
}
\endgroup
\end{table}

\paragraph{Controlled Inference Policies.}

Table~\ref{tab:controlled-policy} compares four inference policies using the same DELVE-trained reasoner, initial proposal, specialist tool, structured observation, and output parser. The online Overall results use the same checkpoint as Table~\ref{tab:main-localization}; the three condition columns report separate controlled diagnostics.
Trained Proposal Only bypasses the specialist and returns the model-side output, including an empty output when no valid proposal is produced.
Direct Tool Execution returns the initial specialist mask when a valid proposal is available and otherwise returns an empty output.
Rule-based Gating uses untuned thresholds: confidence $\ge0.5$ and component count $\le3$ define reliability; if reliable, proposal--tool-box IoU $<0.3$ selects the tool tight box and otherwise the proposal; an unreliable response selects abstention. The gate does not perform \Refine.
DELVE instead learns to select among \textsc{Keep}, \textsc{Refine}, \textsc{Override}, and \textsc{Abstain}.
The results show that stronger proposal grounding already provides a competitive baseline, but learned arbitration achieves the strongest overall performance by selectively using specialist masks, model-side fallback, refinement, and abstention under different interaction conditions. A feature-matched XGBoost gate obtains 0.483 Loc.\ IoU and 0.752 Abs.\ Acc.; it also lacks \Refine. In controlled diagnostics, Direct Tool leads on agreement (0.876 vs.\ 0.814), while Proposal Only leads on tool failure (0.781 vs.\ 0.768).

\paragraph{Additional Arbitration Analysis.}
On 500 held-out online cases without controlled interventions, DELVE/Rule/Direct achieve 0.564/0.506/0.490 Loc.\ IoU; replacing \Refine's second-call mask with the initial mask lowers DELVE to 0.553. Further grouping and replay results are reported in Supplement F.1--F.2.

\paragraph{Qualitative Results.}

Figure~\ref{fig:qualitative} presents one representative trajectory for each arbitration action.
Under model-tool agreement, \textsc{Keep} commits the reliable specialist mask, whereas \textsc{Refine} converts recoverable disagreement into a revised proposal and refined mask.
When the specialist response is unreliable, \textsc{Override} rejects it and retains the model-side region; when neither source provides sufficient support, \textsc{Abstain} suppresses localization.

\label{sec:efficiency-generalization}

\section{Conclusion}

We introduced DELVE, a framework for model-tool arbitration in medical reasoning localization. DELVE preserves the model proposal, summarizes the specialist response, and selects among accepting, refining, overriding, or suppressing the resulting evidence. DELVE-Traj and the two-stage learning procedure enable the policy to learn both arbitration decisions and action-conditioned localization, while MedArbLoc-Bench evaluates behavior across complementary model-tool conditions. The results suggest a broader design principle for model-tool systems: specialist outputs should be explicitly evaluated against retained model-side evidence before they determine the final output.

\section*{Acknowledgments}
This work is supported by National Natural Science Foundation of China (NSFC 62371325, U26A2051), Sichuan Science and Technology Program 2025NSFJQ0050, Sichuan Science and Technology Program 2024ZDZX0018, and Opening Foundation of Agile and Intelligent Computing Key Laboratory of Sichuan Province, and by the Open Research Fund of the State Key Laboratory of Brain-Machine Intelligence, Zhejiang University (Grant No.BMI2600017).

\bibliography{DELVE-aaai2027}

@article{li2023llavamed,
  title={Llava-med: Training a large language-and-vision assistant for biomedicine in one day},
  author={Li, Chunyuan and Wong, Cliff and Zhang, Sheng and Usuyama, Naoto and Liu, Haotian and Yang, Jianwei and Naumann, Tristan and Poon, Hoifung and Gao, Jianfeng},
  journal={Advances in Neural Information Processing Systems},
  volume={36},
  pages={28541--28564},
  year={2023}
}

@inproceedings{moor2023medflamingo,
  title     = {{Med-Flamingo}: A Multimodal Medical Few-Shot Learner},
  author    = {Moor, Michael and Huang, Qian and Wu, Shirley and Yasunaga, Michihiro
               and Dalmia, Yash and Leskovec, Jure and Zakka, Cyril
               and Pontes Reis, Eduardo and Rajpurkar, Pranav},
  booktitle = {Proceedings of the Machine Learning for Health Symposium},
  series    = {Proceedings of Machine Learning Research},
  volume    = {225},
  pages     = {353--367},
  year      = {2023}
}

@article{wu2025radfm,
  title   = {Towards Generalist Foundation Model for Radiology by Leveraging
             Web-Scale 2D\&3D Medical Data},
  author  = {Wu, Chaoyi and Zhang, Xiaoman and Zhang, Ya and Hui, Hui
             and Wang, Yanfeng and Xie, Weidi},
  journal = {Nature Communications},
  volume  = {16},
  pages   = {7866},
  year    = {2025},
  doi     = {10.1038/s41467-025-62385-7}
}

@article{shao2024deepseekmath,
  title={DeepSeekMath: Pushing the Limits of Mathematical Reasoning in Open Language Models},
  author={Shao, Zhihong and Wang, Peiyi and Zhu, Qihao and Xu, Runxin and Song, Junxiao and Bi, Xiao and Zhang, Haowei and Zhang, Mingchuan and Li, Y. K. and Wu, Y. and Guo, Daya},
  journal={arXiv preprint arXiv:2402.03300},
  year={2024}
}

@article{sellergren2025medgemma,
  title         = {{MedGemma} Technical Report},
  author        = {Sellergren, Andrew and others},
  journal       = {arXiv preprint arXiv:2507.05201},
  year          = {2025},
  eprint        = {2507.05201},
  archivePrefix = {arXiv},
  primaryClass  = {cs.AI}
}

@article{xu2025lingshu,
  title         = {{Lingshu}: A Generalist Foundation Model for Unified
                   Multimodal Medical Understanding and Reasoning},
  author        = {{LASA Team} and Xu, Weiwen and Chan, Hou Pong and Li, Long and Aljunied, Mahani
                   and Yuan, Ruifeng and Wang, Jianyu and Xiao, Chenghao
                   and Chen, Guizhen and Liu, Chaoqun and Li, Zhaodonghui
                   and Sun, Yu and Shen, Junao and Wang, Chaojun and Tan, Jie
                   and Zhao, Deli and Xu, Tingyang and Zhang, Hao and Rong, Yu},
  journal       = {arXiv preprint arXiv:2506.07044},
  year          = {2025},
  eprint        = {2506.07044},
  archivePrefix = {arXiv},
  primaryClass  = {cs.AI}
}

@inproceedings{boecking2022biovil,
  title     = {Making the Most of Text Semantics to Improve Biomedical
               Vision--Language Processing},
  author    = {Boecking, Benedikt and Usuyama, Naoto and Bannur, Shruthi
               and Castro, Daniel C. and Schwaighofer, Anton and Hyland, Stephanie
               and Wetscherek, Maria and Naumann, Tristan and Nori, Aditya
               and Alvarez-Valle, Javier and Poon, Hoifung and Oktay, Ozan},
  booktitle = {European Conference on Computer Vision},
  pages     = {1--21},
  publisher = {Springer},
  year      = {2022},
  doi       = {10.1007/978-3-031-20059-5_1}
}

@article{boecking2024mscxr,
  title   = {{MS-CXR}: Making the Most of Text Semantics to Improve
             Biomedical Vision-Language Processing},
  author  = {Boecking, Benedikt and Usuyama, Naoto and Bannur, Shruthi
             and {Coelho de Castro}, Daniel and Schwaighofer, Anton
             and Hyland, Stephanie and Sharma, Harshita
             and Wetscherek, Maria Teodora and Naumann, Tristan and Nori, Aditya
             and {Alvarez Valle}, Javier and Poon, Hoifung and Oktay, Ozan},
  journal = {PhysioNet},
  year    = {2024},
  note    = {Version 1.1.0},
  doi     = {10.13026/9g2z-jg61}
}

@inproceedings{ichinose2023visualgroundingct,
  title     = {Visual Grounding of Whole Radiology Reports for 3D CT Images},
  author    = {Ichinose, Akimichi and Hatsutani, Taro and Nakamura, Keigo
               and Kitamura, Yoshiro and Iizuka, Satoshi
               and Simo-Serra, Edgar and Kido, Shoji and Tomiyama, Noriyuki},
  booktitle = {Medical Image Computing and Computer Assisted Intervention},
  pages     = {611--621},
  publisher = {Springer},
  year      = {2023}
}

@inproceedings{lai2024lisa,
  title     = {{LISA}: Reasoning Segmentation via Large Language Model},
  author    = {Lai, Xin and Tian, Zhuotao and Chen, Yukang and Li, Yanwei
               and Yuan, Yuhui and Liu, Shu and Jia, Jiaya},
  booktitle = {Proceedings of the IEEE/CVF Conference on Computer Vision
               and Pattern Recognition},
  pages     = {9579--9589},
  year      = {2024}
}

@inproceedings{yan2026medreasoner,
  title={Medreasoner: Reinforcement learning drives reasoning grounding from clinical thought to pixel-level precision},
  author={Yan, Zhonghao and Diao, Muxi and Yang, Yuxuan and Jing, Ruoyan and Xu, Jiayuan and Zhang, Kaizhou and Yang, Lele and Liu, Yanxi and Liang, Kongming and Ma, Zhanyu},
  booktitle={Proceedings of the AAAI Conference on Artificial Intelligence},
  volume={40},
  number={14},
  pages={11577--11585},
  year={2026}
}

@inproceedings{shen2023hugginggpt,
  title     = {{HuggingGPT}: Solving AI Tasks with ChatGPT and Its Friends
               in Hugging Face},
  author    = {Shen, Yongliang and Song, Kaitao and Tan, Xu and Li, Dongsheng
               and Lu, Weiming and Zhuang, Yueting},
  booktitle = {Advances in Neural Information Processing Systems},
  volume    = {36},
  pages     = {38154--38180},
  year      = {2023}
}

@inproceedings{gupta2023visprog,
  title     = {Visual Programming: Compositional Visual Reasoning without Training},
  author    = {Gupta, Tanmay and Kembhavi, Aniruddha},
  booktitle = {Proceedings of the IEEE/CVF Conference on Computer Vision
               and Pattern Recognition},
  pages     = {14953--14962},
  year      = {2023},
  doi       = {10.1109/CVPR52729.2023.01436}
}

@inproceedings{jiang2026ibisagent,
  title     = {{IBISAgent}: Reinforcing Pixel-Level Visual Reasoning in MLLMs
               for Universal Biomedical Object Referring and Segmentation},
  author    = {Jiang, Yankai and Li, Qiaoru and Xu, Binlu and Sun, Haoran
               and Ding, Chao and Dong, Junting and Cai, Yuxiang
               and Zhang, Xuhong and Yin, Jianwei},
  booktitle = {Proceedings of the IEEE/CVF Conference on Computer Vision
               and Pattern Recognition},
  pages     = {20996--21005},
  year      = {2026}
}

@article{liu2026medsamagent,
  title         = {{MedSAM-Agent}: Empowering Interactive Medical Image
                   Segmentation with Multi-Turn Agentic Reinforcement Learning},
  author        = {Liu, Shengyuan and Bao, Liuxin and Yang, Qi and Geng, Wanting
                   and Zheng, Boyun and Li, Chenxin and Chen, Wenting
                   and Peng, Houwen and Yuan, Yixuan},
  journal       = {arXiv preprint arXiv:2602.03320},
  year          = {2026},
  eprint        = {2602.03320},
  archivePrefix = {arXiv},
  primaryClass  = {cs.CV}
}

@article{liu2025segzero,
  title   = {Seg-Zero: Reasoning-Chain Guided Segmentation via Cognitive Reinforcement},
  author  = {Liu, Yuqi and Peng, Bohao and Zhong, Zhisheng and Yue, Zihao and Lu, Fanbin and Yu, Bei and Jia, Jiaya},
  journal = {arXiv preprint arXiv:2503.06520},
  year    = {2025}
}

@inproceedings{kirillov2023segment,
  title     = {Segment Anything},
  author    = {Kirillov, Alexander and Mintun, Eric and Ravi, Nikhila and Mao, Hanzi and Rolland, Chloe and Gustafson, Laura and Xiao, Tete and Whitehead, Spencer and Berg, Alexander C. and Lo, Wan-Yen and Doll{\'a}r, Piotr and Girshick, Ross},
  booktitle = {Proceedings of the IEEE/CVF International Conference on Computer Vision},
  pages     = {4015--4026},
  year      = {2023}
}

@article{ma2024medsam,
  title   = {Segment Anything in Medical Images},
  author  = {Ma, Jun and He, Yuting and Li, Feifei and Han, Lin and You, Chenyu and Wang, Bo},
  journal = {Nature Communications},
  volume  = {15},
  number  = {1},
  pages   = {654},
  year    = {2024},
  doi     = {10.1038/s41467-024-44824-z}
}

@article{bai2025qwen25vl,
  title   = {{Qwen2.5-VL} Technical Report},
  author  = {Bai, Shuai and Chen, Keqin and Liu, Xuejing and Wang, Jialin
             and Ge, Wenbin and Song, Sibo and Dang, Kai and Wang, Peng
             and Wang, Shijie and Tang, Jun and Zhong, Humen and Zhu, Yuanzhi
             and Yang, Mingkun and Li, Zhaohai and Wan, Jianqiang
             and Wang, Pengfei and Ding, Wei and Fu, Zheren and Xu, Yiheng
             and Ye, Jiabo and Zhang, Xi and Xie, Tianbao and Cheng, Zesen
             and Zhang, Hang and Yang, Zhibo and Xu, Haiyang and Lin, Junyang},
  journal = {arXiv preprint arXiv:2502.13923},
  year    = {2025},
  eprint  = {2502.13923},
  archivePrefix = {arXiv},
  primaryClass  = {cs.CV}
}

@article{zhu2025internvl3,
  title={Internvl3: Exploring advanced training and test-time recipes for open-source multimodal models},
  author={Zhu, Jinguo and Wang, Weiyun and Chen, Zhe and Liu, Zhaoyang and Ye, Shenglong and Gu, Lixin and Tian, Hao and Duan, Yuchen and Su, Weijie and Shao, Jie and others},
  journal={arXiv preprint arXiv:2504.10479},
  year={2025}
}

@article{huang2025medsegr,
  title   = {{MedSeg-R}: Reasoning Segmentation in Medical Images
             with Multimodal Large Language Models},
  author  = {Huang, Yu and Peng, Zelin and Zhao, Yichen and Yang, Piao
             and Yang, Xiaokang and Shen, Wei},
  journal = {arXiv preprint arXiv:2506.10465},
  year    = {2025},
  eprint  = {2506.10465},
  archivePrefix = {arXiv},
  primaryClass  = {cs.CV}
}

@article{trinh2025prsmed,
  title={Prs-med: Position reasoning segmentation with vision-language model in medical imaging},
  author={Trinh, Quoc-Huy and Nguyen, Minh-Van and Peng, Jung and Bagci, Ulas and Jha, Debesh},
  journal={arXiv e-prints},
  pages={arXiv--2505},
  year={2025}
}

@article{liu2025medsam3,
  title   = {{MedSAM3}: Delving into Segment Anything with Medical Concepts},
  author  = {Liu, Anglin and Xue, Rundong and Cao, Xu R. and Shen, Yifan
             and Lu, Yi and Li, Xiang and Chen, Qianqian and Chen, Jintai},
  journal = {arXiv preprint arXiv:2511.19046},
  year    = {2025},
  eprint  = {2511.19046},
  archivePrefix = {arXiv},
  primaryClass  = {cs.CV}
}

@inproceedings{huang2021gloria,
  title     = {{GLoRIA}: A Multimodal Global-Local Representation Learning Framework for Label-Efficient Medical Image Recognition},
  author    = {Huang, Shih-Cheng and Shen, Liyue and Lungren, Matthew P. and Yeung, Serena},
  booktitle = {Proceedings of the IEEE/CVF International Conference on Computer Vision},
  pages     = {3942--3951},
  year      = {2021}
}

@inproceedings{wu2023medklip,
  title     = {{MedKLIP}: Medical Knowledge Enhanced Language-Image Pre-Training for X-ray Diagnosis},
  author    = {Wu, Chaoyi and Zhang, Xiaoman and Zhang, Ya and Wang, Yanfeng and Xie, Weidi},
  booktitle = {Proceedings of the IEEE/CVF International Conference on Computer Vision},
  pages     = {21372--21383},
  year      = {2023}
}

@inproceedings{ren2024pixellm,
  title     = {{PixelLM}: Pixel Reasoning with Large Multimodal Model},
  author    = {Ren, Zhongwei and Huang, Zhicheng and Wei, Yunchao and Zhao, Yao and Fu, Dongmei and Feng, Jiashi and Jin, Xiaojie},
  booktitle = {Proceedings of the IEEE/CVF Conference on Computer Vision and Pattern Recognition},
  pages     = {26374--26383},
  year      = {2024}
}

@article{lu2023chameleon,
  title={Chameleon: Plug-and-play compositional reasoning with large language models},
  author={Lu, Pan and Peng, Baolin and Cheng, Hao and Galley, Michel and Chang, Kai-Wei and Wu, Ying Nian and Zhu, Song-Chun and Gao, Jianfeng},
  journal={Advances in Neural Information Processing Systems},
  volume={36},
  pages={43447--43478},
  year={2023}
}

@inproceedings{lu2026vistar1,
  title     = {Scaling Agentic Reinforcement Learning for Tool-Integrated Reasoning in VLMs},
  author    = {Lu, Meng and Xu, Ran and Fang, Yi and Zhang, Wenxuan and Yu, Yue and Srivastava, Gaurav and Zhuang, Yuchen and Elhoseiny, Mohamed and Fleming, Charles and Yang, Carl and Tu, Zhengzhong and Xie, Yang and Xiao, Guanghua and Jin, Di and Shi, Wenqi and Wang, Xuan},
  booktitle = {Proceedings of the IEEE/CVF Conference on Computer Vision and Pattern Recognition},
  pages     = {26518--26529},
  year      = {2026}
}

@inproceedings{polamreddy2026cgreasoner,
  title     = {{CG-Reasoner}: Centroid-Guided Positional Reasoning Segmentation for Medical Imaging with a Robust Visual-Text Consistency Metric},
  author    = {Polamreddy, Lakshmikar Reddy and Ma, Ming},
  booktitle = {Proceedings of the IEEE/CVF Conference on Computer Vision and Pattern Recognition},
  pages     = {1472--1481},
  year      = {2026}
}

@article{ma2025medsam2,
  title         = {{MedSAM2}: Segment Anything in 3D Medical Images and Videos},
  author        = {Ma, Jun and Yang, Zongxin and Kim, Sumin and Chen, Bihui and Baharoon, Mohammed and Fallahpour, Adibvafa and Asakereh, Reza and Lyu, Hongwei and Wang, Bo},
  journal       = {arXiv preprint arXiv:2504.03600},
  year          = {2025},
  eprint        = {2504.03600},
  archivePrefix = {arXiv},
  primaryClass  = {cs.CV}
}

@misc{doshi2025gemini3pro,
  author       = {Doshi, Rohan},
  title        = {Gemini 3 Pro: The Frontier of Vision AI},
  year         = {2025},
  month        = dec,
  day          = {5},
  howpublished = {Google Blog},
  url          = {https://blog.google/innovation-and-ai/technology/developers-tools/gemini-3-pro-vision/},
  note         = {Accessed: 2026-07-28}
}

@inproceedings{cheng2025interactive,
  title={Interactive medical image segmentation: A benchmark dataset and baseline},
  author={Cheng, Junlong and Fu, Bin and Ye, Jin and Wang, Guoan and Li, Tianbin and Wang, Haoyu and Li, Ruoyu and Yao, He and Cheng, Junren and Li, JingWen and others},
  booktitle={Proceedings of the Computer Vision and Pattern Recognition Conference},
  pages={20841--20851},
  year={2025}
}

@article{huang2025medplib,
  title = {Towards a Multimodal Large Language Model with Pixel-Level Insight for Biomedicine},
  author = {Huang, Xiaoshuang and Shen, Lingdong and Liu, Jia and Shang, Fangxin and Li, Hongxiang and Huang, Haifeng and Yang, Yehui},
  journal = {Proceedings of the AAAI Conference on Artificial Intelligence},
  volume = {39},
  number = {4},
  pages = {3779--3787},
  year = {2025},
  doi = {10.1609/aaai.v39i4.32394}
}

@inproceedings{chen2025mimo,
  title = {{MIMO}: A Medical Vision Language Model with Visual Referring Multimodal Input and Pixel Grounding Multimodal Output},
  author = {Chen, Yanyuan and Xu, Dexuan and Huang, Yu and Zhan, Songkun and Wang, Hanpin and Chen, Dongxue and Wang, Xueping and Qiu, Meikang and Li, Hang},
  booktitle = {Proceedings of the IEEE/CVF Conference on Computer Vision and Pattern Recognition},
  pages = {24732--24741},
  year = {2025}
}

\end{document}